\pdfoutput=1
\documentclass[letterpaper,10pt,conference]{ieeeconf}

\IEEEoverridecommandlockouts
\usepackage[T1]{fontenc}
\usepackage[utf8]{inputenc}
\usepackage{amsmath}
\usepackage{amssymb}
\usepackage{graphicx}
\usepackage{cuted}
\usepackage{capt-of}

\usepackage{booktabs}
\usepackage{array}
\usepackage[table]{xcolor}
\usepackage{url}
\usepackage{balance}
\let\labelindent\relax
\usepackage{enumitem}
\usepackage{cite}

\makeatletter
\let\NAT@parse\undefined
\makeatother

\usepackage[hidelinks]{hyperref}

\newcommand{\steer}{TETHER}
\newcommand{\highlight}{\rowcolor{cyan!10}}
\newcommand{\raw}{\mathrm{raw}}
\newcommand{\fused}{\mathrm{fused}}
\newcommand{\minisection}[1]{%
  \refstepcounter{subsection}%
  \vspace{4pt}\noindent{\bf \thesubsection\ #1}%
}
\title{
\textbf{TETHER: Causal Plug-and-Play Refinement
for Frozen Surgical Stereo Estimators}
}

\author{Leonardo Pampaloni and Andreas M{\o}gelmose%
\thanks{The authors are with the Visual Analysis and Perception Lab,
Aalborg University, 9000 Aalborg, Denmark.\protect\\
{\tt\small \{lepa, anmo\}@create.aau.dk}}%
}

\begin{document}

\maketitle
\thispagestyle{empty}
\pagestyle{empty}
\begin{abstract}
Most stereo estimators used in robot-assisted endoscopic surgery process each
frame independently, and their predictions can fluctuate under specularities,
weak texture, tissue deformation, tool occlusion, and camera motion. Existing
video-stereo methods address this instability by coupling temporal reasoning
to a specific estimator. We ask whether a single causal refiner can instead
be trained once and transferred unchanged across heterogeneous frozen
estimators. We present \steer, a 154,874-parameter causal plug-and-play refiner that
uses only a frozen estimator's disparity and shared motion evidence to predict
a per-pixel mixing weight that bounds the refined output between the current
estimate and motion-aligned memory. It accesses neither internal features nor
future frames, enabling streaming refinement within robotic perception loops.
Trained on predictions from three estimators, the same \steer\ model improves
mean EPE for all five evaluated stereo estimators across development, held-out, and out-of-domain data: all 15 estimator\texttimes evaluation-regime combinations improve, including two estimators never used for training or model selection. On DRENDS, used only for evaluation, \steer\ improves disparity EPE, cache-grid Bad3, and metric-depth MAE and RMSE in all 25 recording\texttimes estimator combinations. With motion alignment and evaluation support held
fixed, \steer\ reduces mean EPE by 3.69\%, compared with 0.59\% for the
best constant-weight blend, while creating fewer new bad pixels. These controlled
comparisons show that the advantage is not explained by temporal averaging
alone.
\end{abstract}

\section{Introduction}
\label{sec:intro}

Reliable online depth is central to robot-assisted minimally invasive surgery,
where geometric perception can support navigation, tool--tissue interaction,
and scene understanding as the procedure unfolds. Stereo endoscopy can recover
this geometry from cameras already available on the surgical platform. Its imagery is nevertheless challenging:
weak texture, non-Lambertian tissue, specularities, smoke, deformable anatomy,
and tool occlusion can all degrade stereo correspondence
\cite{allan2021scared,edwards2022servct}. Modern stereo estimators
\cite{lipson2021raftstereo,li2022crestereo,bartolomei2025stereoanywhere,
min2025s2m2,wen2026fastfoundationstereo} produce increasingly accurate
frame-wise disparity, but independent frame processing provides no mechanism
requiring successive predictions to remain geometrically coherent.

\begin{figure}[!t]
\centering
\includegraphics[width=\columnwidth]{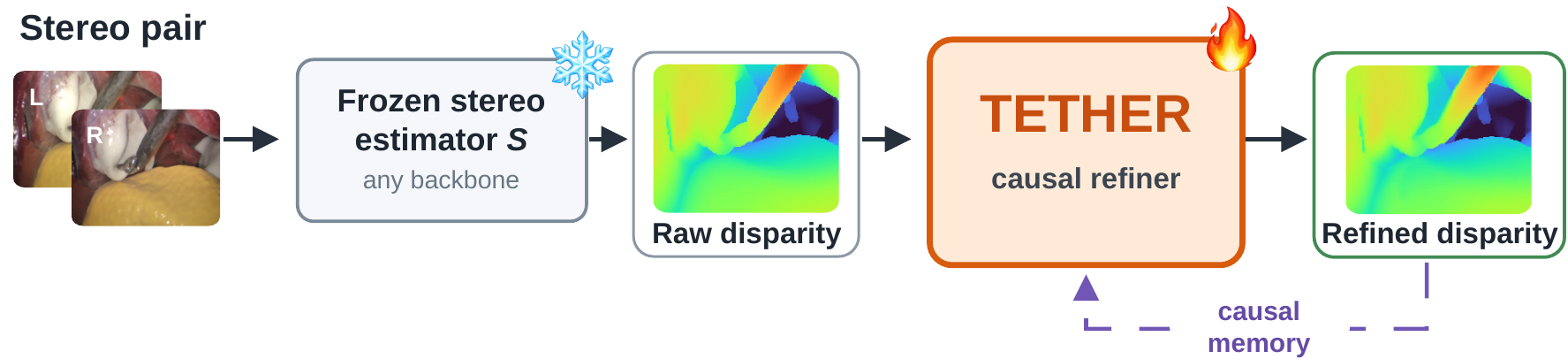}
\caption{
TETHER is a causal plug-and-play refinement module for frozen stereo
estimators. Snowflakes indicate frozen components and the flame the trainable
TETHER module. Refinement uses only causal motion-aligned history, without
accessing estimator internals or future frames.
}
\label{fig:system}
\end{figure}

Video-stereo methods add temporal reasoning
\cite{karaev2023dynamicstereo,li2023codd,jing2024bida,
wang2025ppm,zeng2024tcstereo}, but typically rely on estimator-specific
representations, jointly designed stereo and temporal components, or future
observations. We instead ask whether one causal module can be trained once and
attached unchanged to heterogeneous frozen estimators. Causality allows a
robotic perception loop to update geometry without waiting for future frames,
while an output-only interface decouples temporal reasoning from the stereo
estimator and requires no cost volumes, hidden states, confidence heads, or
access to its training pipeline. Figure~\ref{fig:system} summarizes this
interface.

We present \steer, a causal black-box temporal refiner for this setting. It
retains the central decision introduced by CODD
\cite{li2023codd}---whether motion-aligned history should influence the
current estimate---but redesigns the interface around externally observable
signals. Frozen optical flow aligns recurrent disparity memory to the current
view, and a shared representation describes the current estimate, aligned
memory, motion, validity, and local disparity agreement. A compact head then
predicts how strongly memory should influence each pixel. The resulting
output is bounded between the current estimate and aligned memory where both
are valid, and is exactly the current estimate elsewhere. Periodic
re-anchoring to raw disparity limits the propagation of refinement errors.

The main contribution of this work is the resulting estimator-independent
temporal policy and the evidence that it transfers unchanged. We train one
checkpoint on predictions from three stereo estimators and evaluate it on
five, including two never used for training or model selection. The same checkpoint improves mean EPE in all $15$ estimator$\times$evaluation-regime combinations and improves disparity and
metric-depth accuracy in all $25$ recording$\times$estimator combinations
on the out-of-domain DRENDS dataset \cite{loza2026drends}, without domain
adaptation.

We next ask whether the gains arise from simple temporal smoothing rather
than from the learned fusion policy. Under identical predictions, motion
alignment, recurrence, and evaluation support, the best constant-weight blend
achieves only $0.59\%$ EPE reduction, compared with $3.69\%$ for \steer, and
turns $3.4\times$ more previously correct pixels into errors. Confidence-based
and residual-based fusion rules likewise fail to match the learned policy.
These controls show that reducing temporal variation alone is insufficient:
a smoother prediction can still be geometrically worse. Separate ablations
show that finite memory re-anchoring prevents recurrent error accumulation,
while removing the convex output constraint trades EPE for Bad1, yielding a less balanced and less seed-stable improvement.

\section{Related Work}
\label{sec:related}

\minisection{Frame-wise stereo estimation.}
Modern stereo estimators include iterative recurrent architectures
\cite{lipson2021raftstereo,li2022crestereo} and models designed for broad
zero-shot generalization
\cite{bartolomei2025stereoanywhere,min2025s2m2,
wen2026fastfoundationstereo}. These methods improve frame-wise disparity but
do not explicitly constrain predictions across time. Our work is
complementary: it treats the stereo estimator as a frozen black box and
refines only its externally observable output. A recent survey provides a
broader account of this progression and its remaining generalization
challenges \cite{tosi2025survey}.

\minisection{Temporal stereo.}\label{sec:rw-temporal}
DynamicStereo \cite{karaev2023dynamicstereo}, CODD \cite{li2023codd},
PPMStereo \cite{wang2025ppm}, TC-Stereo \cite{zeng2024tcstereo}, and
Stereo Any Video \cite{jing2025stereoanyvideo} integrate temporal reasoning
into a stereo pipeline through backbone-specific features, states, or
geometric inputs. CODD is the closest causal design to ours, but is backbone-transferable rather than output-only: its fusion consumes native stereo features, and its temporal
candidate comes from a learned per-pixel SE(3) motion module. Our frozen
estimators expose only disparity and no common internal feature space, so
applying CODD would require backbone-specific integration and training. We
instead retain its reset-and-fusion principle over shared external evidence,
but do not report the full CODD model as a matched baseline. Point-based monocular fusion instead requires an explicit global
3D memory \cite{khan2023pointfusion}. BiDAStabilizer \cite{jing2024bida}
can refine frozen-estimator outputs, making it a closer experimental
comparator, but uses non-causal bidirectional propagation. \steer\ targets
causal output-space refinement with one checkpoint shared across estimators.

\minisection{Output-space temporal refinement.}
Consistent video depth has been pursued through per-video geometric
optimization \cite{luo2020consistent}, task-agnostic blind stabilization
\cite{lai2018blind}, recurrent plug-and-play post-processing
\cite{li2023practical}, and neural stabilizers \cite{wang2023nvds}.
More recently, VDPP performs RGB-free geometric post-processing of predictions
from arbitrary monocular image-depth models \cite{yoon2026vdpp}. These
approaches either optimize or directly regress a refined depth prediction,
whereas \steer\ predicts only a bounded mixing weight between the current
disparity and motion-aligned memory. Monocular video-depth models also use
memory and attention \cite{yasarla2023mamo} or dedicated spatio-temporal and
diffusion priors
\cite{hu2025depthcrafter,chen2025videodepthanything}, but operate in a
different output and deployment setting. Continual stereo adaptation
\cite{poggi2022continual} instead updates the estimator itself, which our
frozen-estimator setting explicitly avoids.

\minisection{Surgical Stereo Geometry.}

SCARED \cite{allan2021scared} provides stereo endoscopic imagery and
structured-light reference at sparse keyframes. Han \emph{et al.}
\cite{han2026scaredc} subsequently introduced SCARED-C, replacing the
kinematics-derived non-keyframe poses with structure-from-motion estimates
and metric scale recovery to obtain densely co-registered RGB-D video.
Our experiments use the quality-controlled subset of SCARED-C described in
Sec.~\ref{sec:experimental}. SERV-CT \cite{edwards2022servct} instead derives
surgical stereo reference from cone-beam CT, while DRENDS
\cite{loza2026drends} provides dynamic, out-of-domain robotic-endoscopy
sequences with temporally filtered ToF geometry.

D4D \cite{docea2026d4d} is used only for the no-reference control in
Sec.~\ref{sec:limits}. Surgical reconstruction methods integrate depth across
multiple views \cite{long2021edssr,recasens2021endodepth}, motivating our
evaluation of both frame-wise disparity and geometry accumulated in the world
frame.

\begin{figure*}[!t]
\vspace{1mm}

\centering
\includegraphics[width=\textwidth]{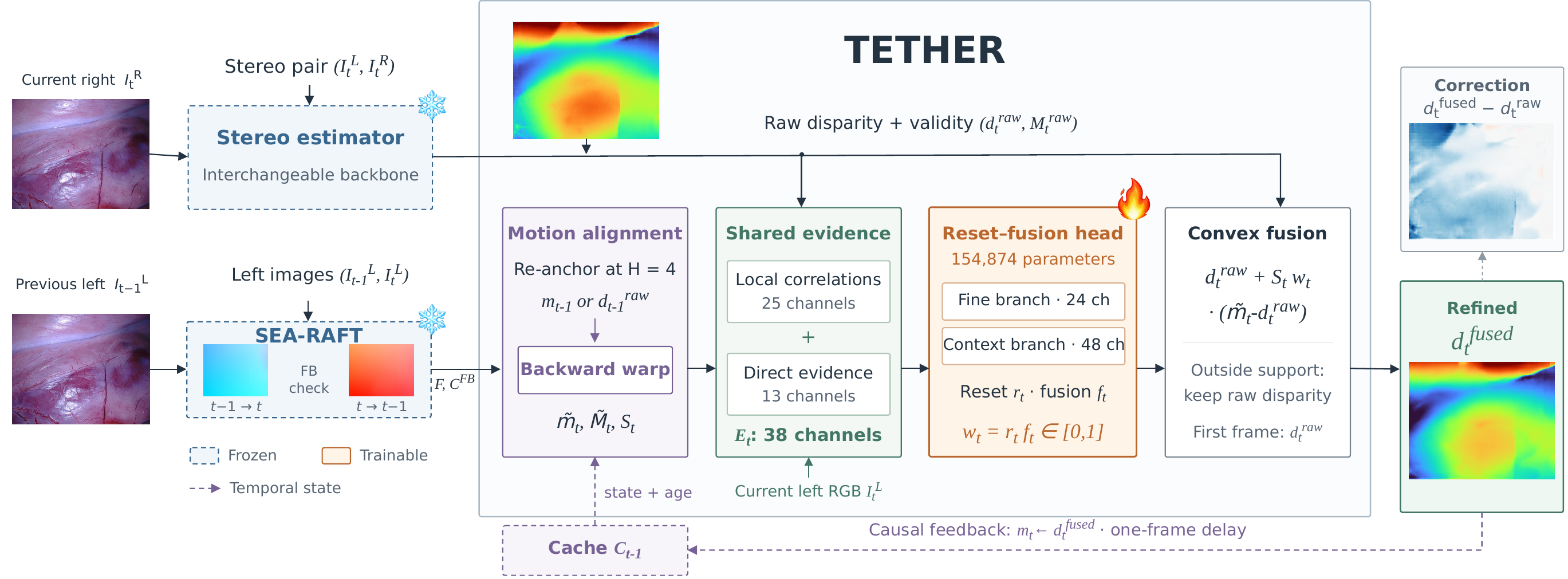}
\caption{
Overview of \steer. Snowflakes mark the frozen stereo and SEA-RAFT networks;
the flame marks the trainable head. Shared external evidence guides bounded
convex fusion between the current disparity and causal motion-aligned memory.
The result is cached for the next frame; no estimator internals or future
frames are used.
}

\label{fig:architecture}
\end{figure*}
\section{Method}
\label{sec:method}

\minisection{External Causal Interface.}

As summarized in Fig.~\ref{fig:architecture}, a frozen stereo estimator $S$
produces positive left-view disparity and validity from the current stereo
pair. The refiner treats $S$ as a black box: it receives no internal features,
hidden state, confidence output, estimator identity, or future frame. Formally,
\begin{equation}
\begin{aligned}
(d_t^{\raw},M_t^{\raw})
    &=S(I_t^L,I_t^R),\\
d_t^{\fused}
    &=T_\theta(d_t^{\raw},M_t^{\raw},I_t^L;\mathcal C_{t-1}).
\end{aligned}
\label{eq:interface}
\end{equation}
The cache $\mathcal C_{t-1}$ contains the preceding left image, raw disparity
and validity, recurrent disparity memory $m_{t-1}$, and its age $a_{t-1}$.
The recurrent memory carries the corresponding raw-validity mask. These
quantities define the complete interface: all subsequent processing uses only
the estimator outputs and cache specified in Eq.~\eqref{eq:interface}.

\minisection{Causal Motion Alignment.}

At time $t$, both $I_{t-1}^L$ and $I_t^L$ are available. Frozen SEA-RAFT
\cite{wang2024searaft}, derived from RAFT \cite{teed2020raft}, estimates flow
in both directions between these observed frames; no future image is used.
Current-to-previous flow aligns the selected memory $\bar m_{t-1}$:
\begin{equation}
p_t(x)=x+F_{t\rightarrow t-1}(x),
\qquad
\widetilde m_t(x)=\bar m_{t-1}(p_t(x)).
\label{eq:warp}
\end{equation}
Sampling is bilinear with zero padding and
\texttt{align\_corners=True}. Warp support is
$\mathcal S_t(x)=\mathbf 1[p_t(x)\in\Omega_{\mathrm c}]$; sampling the
historical validity mask at these coordinates, thresholding at $0.999$, and
intersecting with $\mathcal S_t$ and $M_t^{\raw}$ gives $\widetilde M_t$.

For $u_t(x)=F_{t\rightarrow t-1}(x)$ and
$v_t(x)=F_{t-1\rightarrow t}(p_t(x))$, forward--backward reliability is
\begin{equation}
\begin{aligned}
e_t^{FB}&=\|u_t+v_t\|_2,\\
\rho_t&=0.5+0.01(\|u_t\|_2+\|v_t\|_2),\\
C_t^{FB}&=\mathcal S_t\exp(-e_t^{FB}/\rho_t).
\end{aligned}
\label{eq:flow-confidence}
\end{equation}
Thus, inconsistent flow receives low confidence and out-of-bounds memory
receives zero support.

\minisection{Shared External Evidence.}

For every estimator, \steer\ constructs the same deterministic $38$-channel
evidence tensor. Of these, $25$ are quarter-resolution local disparity
correlations
$c(a,b)=1-\min(|a-b|,4)/4$: eight self-correlations for $d_t^{\raw}$, eight
for $\widetilde m_t$, and nine cross-correlations between them over a dilated
$3\times3$ neighbourhood. They are bilinearly upsampled to the cache grid.

The remaining $13$ channels are $d_t^{\raw}$, $\widetilde m_t$, their signed
and absolute residuals, flow components and magnitude, $C_t^{FB}$,
$\mathcal S_t$, $\widetilde M_t$, and current left RGB. Disparities are
clipped to $[0,64]$ and divided by $64$; signed and absolute residuals to
$[-16,16]$ and $[0,16]$ and divided by $16$; flow components and magnitude to
$[-32,32]$ and $[0,32]$ and divided by $32$; RGB is scaled to $[-1,1]$.
Normalisation is fixed before training. The representation contains no learned
features, ground truth, estimator identity, or future observations;
Sec.~\ref{sec:ablations} compares variants augmented with frozen ResNet-18
features \cite{he2016resnet}.

\minisection{Reset-and-Fusion Decision Head.}

We retain CODD's two-gate decomposition and convex fusion principle
\cite{li2023codd}, but use the estimator-independent evidence above. Let
$\mathrm C_k(a{\to}b)$ denote a $k\times k$ convolution. The fine branch
applies $\mathrm C_3(38{\to}24)$--GN($8$)--SiLU and one residual block at
cache resolution. Average pooling by $2$, followed by a stride-$2$
$\mathrm C_3(24{\to}48)$--GN($8$)--SiLU, produces a quarter-resolution
context map processed by three residual blocks. Each residual block is
$\mathrm C_3$--GN($8$)--SiLU--$\mathrm C_3$--GN($8$) with an identity skip and a final SiLU.
All convolutions are bias-free except the gate outputs.

For the resulting fine and context maps $h_t^f$ and $h_t^c$, let
$\operatorname{Up}_4$ denote $4\times$ spatial upsampling. The gates are
\begin{equation}
\begin{aligned}
r_t&=\sigma\!\left(\mathrm C_3
   ([h_t^f;\operatorname{Up}_4(h_t^c)])\right),\\
f_t&=\operatorname{Up}_4\!\left(\sigma(\mathrm C_1(h_t^c))\right),\\
w_t&=r_t\odot f_t ,
\end{aligned}
\label{eq:gates}
\end{equation}
where $[\cdot\,;\cdot]$ is channel-wise concatenation and $\odot$ is
element-wise multiplication. The head has $154{,}874$ trainable parameters;
quarter-resolution context processing reduces its spatial cost by $16\times$
relative to full resolution.

Fusion is allowed only where the raw estimate, aligned memory, and warp are
valid:
\begin{equation}
\mathcal V_t
=
M_t^{\raw}\wedge\widetilde M_t\wedge\mathcal S_t .
\label{eq:support}
\end{equation}
The output is
\begin{equation}
d_t^{\fused}
=
\begin{cases}
(1-w_t)d_t^{\raw}+w_t\widetilde m_t,
& \mathcal V_t=1,\\
d_t^{\raw}, & \mathcal V_t=0.
\end{cases}
\label{eq:fusion}
\end{equation}
Since $r_t,f_t\in[0,1]$, the refined disparity remains between the raw
estimate and aligned memory on valid support and equals the raw estimate
elsewhere. Sections~\ref{sec:ablations} and \ref{sec:masking} evaluate these
constraints. Zero-initialized gate convolutions with biases $-2$ and $0$
give an initial effective fusion weight of approximately $0.06$.

\minisection{Bounded Corrected-State Recurrence.}
\label{sec:recurrence}

Corrected-state recurrence lets alignment and fusion errors affect later
frames, so we bound its lifetime. A sequence starts with
$m_0=d_0^{\raw}$ and $a_0=0$. Before frame $t$, the aligned memory and its
updated age are
\begin{equation}
\begin{aligned}
\bar m_{t-1}
&=
\begin{cases}
d_{t-1}^{\raw}, & a_{t-1}\ge H,\\
m_{t-1},        & a_{t-1}<H,
\end{cases}\\
a_t
&=
\begin{cases}
1,             & a_{t-1}\ge H,\\
a_{t-1}+1,     & a_{t-1}<H.
\end{cases}
\end{aligned}
\label{eq:recurrence}
\end{equation}
After refinement, the cache always receives $m_t=d_t^{\fused}$. Both
propagated and re-anchored memory carry $M_{t-1}^{\raw}$ because
Eq.~\eqref{eq:fusion} preserves raw validity and re-anchoring copies it
directly. The evaluated policy uses age alone with $H=4$: each four-step cycle
contains one raw re-anchor and three propagated fused states, with mean state
age $(H+1)/2$.

\begin{table*}[t]
\vspace{3mm}

\centering
\caption{
Main transfer results for the frozen seed-$0$ checkpoint. Entries report raw $\rightarrow$ \textbf{\steer}. EPE is measured in cache-grid disparity pixels, Bad3$_{\mathrm{c}}$ is in percentage, and depth MAE and RMSE are in millimetres. On DRENDS~\cite{loza2026drends}, all $100$ cell--metric pairs improve (smallest relative reduction: $1.84\%$). $^{*}$~marks estimators never seen during refiner training, validation, or model selection.
}
\label{tab:grid}
\footnotesize
\newcommand{\res}[2]{#1\,$\rightarrow$\,\textbf{#2}}
\renewcommand{\arraystretch}{1.2}
\setlength{\tabcolsep}{10pt}
\begin{tabular}{@{}l cccccc@{}}
\toprule
& \multicolumn{2}{c}{SCARED-C~\cite{han2026scaredc}}
& \multicolumn{4}{c}{DRENDS~\cite{loza2026drends}} \\
\cmidrule(lr){2-3} \cmidrule(l){4-7}
Estimator
& D2 EPE$_{\mathrm{c}}$ [px] $\downarrow$
& D7 EPE$_{\mathrm{c}}$ [px] $\downarrow$
& EPE$_{\mathrm{c}}$ [px] $\downarrow$
& Bad3$_{\mathrm{c}}$ [\%] $\downarrow$
& MAE [mm] $\downarrow$
& RMSE [mm] $\downarrow$ \\
\midrule
S$^2$M$^2$-S~\cite{min2025s2m2}
& \res{0.270}{0.266}
& \res{0.518}{0.499}
& \res{1.348}{1.281}
& \res{4.25}{3.66}
& \res{14.8}{14.3}
& \res{17.7}{17.1} \\

RAFT-Stereo~\cite{lipson2021raftstereo}
& \res{0.269}{0.262}
& \res{0.467}{0.430}
& \res{1.312}{1.237}
& \res{4.29}{3.56}
& \res{14.8}{14.1}
& \res{17.6}{16.9} \\

Stereo Anywhere~\cite{bartolomei2025stereoanywhere}
& \res{0.302}{0.278}
& \res{0.477}{0.441}
& \res{1.369}{1.283}
& \res{4.59}{3.74}
& \res{15.2}{14.5}
& \res{18.0}{17.3} \\

CREStereo$^{*}$~\cite{li2022crestereo}
& \res{0.267}{0.258}
& \res{0.516}{0.491}
& \res{1.303}{1.230}
& \res{4.57}{3.88}
& \res{14.5}{13.9}
& \res{17.5}{16.9} \\

Fast-FoundationStereo$^{*}$~\cite{wen2026fastfoundationstereo}
& \res{0.272}{0.266}
& \res{0.482}{0.464}
& \res{1.284}{1.223}
& \res{4.07}{3.60}
& \res{14.3}{13.8}
& \res{17.4}{16.8} \\
\bottomrule
\end{tabular}
\end{table*}

\minisection{Training Objective.}

For ground-truth disparity $d_t^\star$, define
$\Delta_t=|d_t^{\raw}-d_t^\star|-|\widetilde m_t-d_t^\star|$, so
$\Delta_t>0$ where memory is more accurate. Training uses pixels with
ground-truth coverage above $0.5$ that satisfy $\mathcal V_t$. Writing
$\langle\cdot\rangle_R$ for the independently normalised mean over the
training support restricted by $R$, the decision loss is
\begin{equation}
\mathcal D_\tau(q)
=
\langle1-q\rangle_{\Delta_t>\tau}
+
\langle q\rangle_{\Delta_t<-\tau}.
\label{eq:decision}
\end{equation}
It drives $q$ toward the better candidate; inside the margin it provides no
gate target. Let $s=180/1280\simeq0.141$ convert native disparity pixels to
cache-grid pixels, with $\tau_r=5s$ and $\tau_f=s$. The objective is
\begin{equation}
\begin{aligned}
\mathcal L={}&\mathcal L_{\mathrm{disp}}
+\mathcal D_{\tau_r}(r_t)
+\mathcal D_{\tau_f}(f_t)\\
&+0.2\,
\langle|f_t-\tfrac12|\rangle_{|\Delta_t|\le\tau_f}.
\end{aligned}
\label{eq:objective}
\end{equation}
Here $\mathcal L_{\mathrm{disp}}$ is a Huber loss on $d_t^{\fused}$ with
$\delta=1$ cache-grid disparity pixel. The first three terms have unit weight;
$0.2$ is the only additional loss weight. No temporal-consistency loss is
used: temporal behaviour arises from learning when aligned memory should
influence the current estimate.

\section{Experimental Protocol}
\label{sec:experimental}

\minisection{Training and Splits.}

We train \steer\ on SCARED-C~\cite{han2026scaredc}, a corrected derivative of
SCARED~\cite{allan2021scared}, using frozen predictions from S$^2$M$^2$-S
\cite{min2025s2m2}, RAFT-Stereo~\cite{lipson2021raftstereo}, and Stereo
Anywhere~\cite{bartolomei2025stereoanywhere}. CREStereo
\cite{li2022crestereo} and Fast-FoundationStereo
\cite{wen2026fastfoundationstereo} are evaluation-only, and estimator identity
is never provided to \steer.

SCARED-C corrects non-keyframe poses for D1, D2, D3, D6, and D7 using
structure from motion and structured-light metric scale, excluding D4 and D5
for unreliable calibration. Our processed release contains $17{,}129$
co-registered frames in $19$ sequences. Before splitting, an
estimator-independent photometric gate rejects two sequences ($208$ frames)
with failed scale recovery or co-registration, leaving $16{,}921$ frames.

D1, D3, and D6 form the training split (ten sequences, $8{,}616$ frames, and
$8{,}606$ causal pairs per estimator), D2 the development split (three
sequences, $4{,}249$ frames), and D7 the held-out split (four sequences). We
train on non-overlapping four-pair clips (one $H=4$ cycle) with batch size 4 using AdamW for 12 epochs, learning rate $2\times10^{-4}$, weight decay $10^{-4}$, and gradient
clipping at $1.0$. Development runs to 100 epochs showed that fused EPE
plateaued by epoch 12, so we fixed this budget before held-out evaluation and
ran three prespecified seeds. During training, the state receives the blend before masking. For each seed, we select one checkpoint by mean
D2 fused EPE across the three training estimators; seeds are never selected.

\minisection{Data and Evaluation Support.}

We evaluate on five recordings from one continuous-video DRENDS phantom
archive~\cite{loza2026drends} ($7{,}476$ of $7{,}500$ curated frames), removing
$24$ frames with RGB--ToF offsets above 100\,ms and a sixth recording with
mismatched frame counts. Selected by download cost rather than content, these
recordings form a convenience rather than representative sample. Frame-wise
metrics use all five; temporal comparisons use the four pairing-eligible
recordings and require original frame identifiers separated by exactly $k$.

All data are evaluated on a $180\times144$ cache grid. Predictions are
area-resized after zeroing invalid values, while validity uses nearest-neighbour
resizing. Ground truth uses validity-weighted area averaging and requires
native valid coverage above $0.5$. Horizontal disparity is scaled by
$180/1280$, making one cache-grid pixel equivalent to $7.11$ native pixels.

SCARED-C uses estimator-specific paired support comprising GT validity, raw
validity, and prescribed temporal supports, fixed before refinement and shared
by raw and refined predictions. DRENDS uses common GT support across
estimators. Invalid frame-wise predictions on these supports receive penalties
of $1{,}000$ cache-grid pixels or 10,000\,mm.

\minisection{Metrics.}
\label{sec:metrics}

We report EPE and Bad$q$, where $q$ is measured in cache-grid disparity
pixels, together with metric-depth MAE and RMSE on DRENDS. Let
$\Delta_k z_t=z_{t+k}-z_t$. Grid-based temporal change error is
\begin{equation}
\operatorname{DTCE}_k(z)=
\left\langle
\left|\Delta_k z_t-\Delta_k d_t^\star\right|
\right\rangle_{M_{\mathrm{eval},t}\wedge M_{\mathrm{eval},t+k}},
\label{eq:dtce}
\end{equation}
for $k\in\{1,2,4,8\}$, with $k=4$ unless stated. Here, $k$ is the
evaluation separation in frames and is unrelated to the recurrence
horizon $H$. DTCE compares disparity changes at the same grid locations
without motion alignment and uses cached values directly.

At threshold $q$, a prediction is good if it is valid and its absolute
error does not exceed $q$, and bad otherwise. Recovered$q$ is the
fraction of the complete evaluation support that changes from raw-bad to
refined-good, while NewBad$q$ is the fraction changing from raw-good to
refined-bad. Because both use the complete support as denominator,
\[
\operatorname{Bad}q_{\raw}
-
\operatorname{Bad}q_{\mathrm{refined}}
=
\operatorname{Recovered}q
-
\operatorname{NewBad}q .
\]
For aggregate relative reductions, raw and refined metrics are averaged
separately over estimator--sequence cells before taking their relative
difference. Across seeds, we report the mean and sample standard deviation
of the per-seed reductions.

\begin{figure*}[t]
    \centering
    \includegraphics[width=\textwidth]{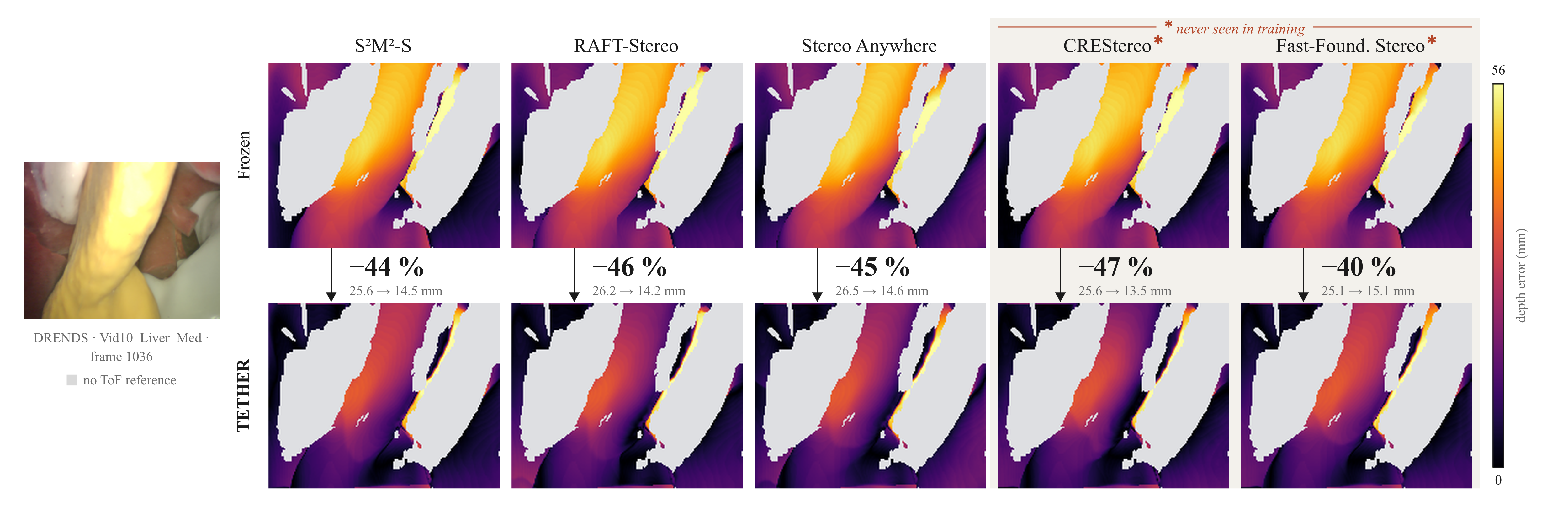}
    \caption{
    TETHER applied to five stereo estimators on an
    out-of-domain DRENDS frame. Depth error against the ToF reference is shown
    before and after refinement; grey indicates missing reference.
    }
    \label{fig:teaser}
\end{figure*}

\section{Results}
\label{sec:results}

\minisection{Transfer Across Estimators and Domains.}
\label{sec:development}
\label{sec:heldout}
\label{sec:drends}

Table~\ref{tab:grid} summarizes raw-to-\steer\ transfer on D2, held-out D7,
and out-of-domain DRENDS.

On D2, $H=4$ reduces mean EPE for all five estimators by $1.41$--$8.19\%$.
This includes CREStereo and Fast-FoundationStereo, never used for training,
validation, or checkpoint selection; all six of their sequence--estimator
cells improve. Overall, $14/15$ D2 cells improve at seed $0$. The sole
exception worsens by $0.28\%$ but improves at the other two seeds.

The frozen checkpoint then improves all five estimators on held-out D7,
reducing mean EPE by $5.54\%$ on average. Bad1 also decreases for every
estimator on both D2 and D7, while held-out depth MAE falls from $2.79$ to
$2.71$\,mm. Across the $15{,}535$ held-out estimator--frame evaluations,
Bad1 improves in $56\%$ and worsens in $14\%$, with the remainder unchanged.

On DRENDS, without adaptation or tuning, disparity EPE, cache-grid Bad3,
metric-depth MAE, and metric-depth RMSE improve in all $25$
recording--estimator cells. Mean EPE decreases by $5.41\%$, while depth MAE
falls from $14.7$ to $14.1$\,mm. Across D2, D7, and DRENDS, mean EPE
therefore improves in all $15$ estimator--evaluation-regime combinations.
Figure~\ref{fig:teaser} illustrates this transfer across the five estimators.

\minisection{Seed Stability.}
\label{sec:seeds}

We repeat training with three prespecified seeds and never select among them.
Across the five estimators, mean relative EPE reduction is
$4.13\pm0.38\%$ on D2 and $5.61\pm0.42\%$ on D7; Bad1 reduction is
$12.73\pm0.32\%$ and $5.84\pm0.22\%$, respectively, where $\pm$ denotes
standard deviation across seeds. All $15$ estimator--regime cells (D2, D7, DRENDS) improve at
every seed on both metrics, and the aggregate effect is positive
for all D2 ($3/3$) and D7 ($4/4$) sequences. Table~\ref{tab:grid} reports the
prespecified seed-$0$ checkpoint, not the best seed.

\minisection{Learned Fusion and Recurrence Controls.}
\label{sec:closure}

CODD is absent from Table~\ref{tab:closure} for the reasons given in Sec.~\ref{sec:rw-temporal}. Our matched controls use the same output-only inputs, alignment, support, recurrent state, and $H=4$ re-anchoring as \steer.
Their output is

\begin{equation}
d_t^{\mathrm{fused}}
=
d_t^{\mathrm{raw}}
+
w_t\bigl(\tilde m_t-d_t^{\mathrm{raw}}\bigr),
\label{eq:policy_fusion}
\end{equation}
so they differ only in how the fusion weight $w_t$ is obtained. The
residual-based control uses
$w_t=\alpha\exp(-|d_t^{\mathrm{raw}}-\tilde m_t|/\tau)$, with
$\alpha$ and $\tau$ selected directly on D2. Table~\ref{tab:closure} compares these fusion rules with \steer\ and with
controls that modify the recurrent state or remove re-anchoring.

\begin{table}
\vspace{2mm}

\centering
\scriptsize
\caption{
Controls on D2, seed $0$. Unlearned fusion rules use fixed $H=4$
recurrence; separate rows modify recurrence. EPE, Bad1, and DTCE are relative
reductions (\%); NewBad1 is the percentage of evaluated pixels that become bad.
Bold marks the best non-oracle result.
}
\label{tab:closure}
\setlength{\tabcolsep}{2pt}
\begin{tabular}{@{}lrrrr@{}}
\toprule
Configuration
& EPE~$\uparrow$
& Bad1~$\uparrow$
& DTCE$_{k=4}$~$\uparrow$
& NewBad1~$\downarrow$ \\
\midrule

Endpoint oracle$^\dagger$
& $12.74$ & $21.87$ & $10.01$ & $0.000$ \\

\midrule

Constant $w{=}0.1$
& $0.19$ & $0.00$ & $2.08$ & $\mathbf{0.033}$ \\

Constant $w{=}0.2$
& $0.35$ & $0.01$ & $3.77$ & $0.066$ \\

Constant $w{=}0.3$
& $0.49$ & $-0.18$ & $5.07$ & $0.103$ \\

Constant $w{=}0.5$
& $0.59$ & $-2.64$ & $\mathbf{6.26}$ & $0.214$ \\

Constant $w{=}2/3$
& $0.30$ & $-8.88$ & $4.88$ & $0.379$ \\

Constant $w{=}1$ (aligned memory)
& $-3.56$ & $-41.70$ & $-13.55$ & $1.072$ \\

$w=C^{\mathrm{FB}}$
& $-2.17$ & $-32.35$ & $-7.10$ & $0.831$ \\

Residual rule (D2-tuned)
& $0.87$ & $0.33$ & $2.88$ & $0.088$ \\

\midrule
\multicolumn{5}{@{}l}{\emph{Recurrence controls}} \\

Previous raw, $H{=}1$, $w{=}1$
& $-0.03$ & $-6.39$ & $-4.33$ & $0.373$ \\

No re-anchor ($H{=}\infty$)
& $-19.17$ & $-143.48$ & $-28.13$ & $2.858$ \\

\midrule
\highlight
\textbf{\steer\ (ours)}
& $\mathbf{3.69}$
& $\mathbf{12.84}$
& $4.99$
& $0.063$ \\

\bottomrule
\end{tabular}

\vspace{1mm}
\raggedright
\scriptsize
$^\dagger$ Privileged endpoint oracle selecting between raw disparity and
aligned memory using ground truth.
\end{table}

Over the constant-weight grid, EPE reduction peaks at $w=0.5$ and turns
negative at $w=1$ (aligned memory alone); no constant weight exceeds
$0.59\%$, versus $3.69\%$ for \steer. Forward--backward confidence as the
weight worsens both EPE and Bad1, and even a two-parameter residual rule
tuned on D2 reaches only $0.87\%$: neither confidence nor raw--memory
disagreement alone explains \steer's gain. The $w=0.5$ blend reduces DTCE
more than \steer\ ($6.26\%$ versus $4.99\%$) but creates $3.4\times$ more
new bad pixels, so greater temporal smoothness does not imply better
geometry.

The recurrence controls matter more than the fusion policy: the warped raw
previous estimate with $H=1$ worsens Bad1, and removing re-anchoring with
the learned head unchanged worsens EPE by $19.17\%$ and Bad1 by
$143.48\%$, making finite re-anchoring a stability mechanism rather than a
tuning detail. The endpoint oracle selects between raw disparity and
aligned memory using ground truth; it is a privileged reference, not an
upper bound on continuous convex fusion. The advantage persists in the
matched DRENDS control with RAFT-Stereo ($5.80\%$ EPE reduction versus
$0.63\%$ for the best unlearned policy).

\minisection{Bounded Recurrence and Horizon Selection.}
\label{sec:horizon}

Increasing $H$ therefore extends the useful lifetime of corrected memory, but
also the interval over which a harmful intervention can propagate. Within the bounded sweep,
$H=4$ improves EPE by $1.20$ percentage points over $H=1$ and $0.67$ over
$H=2$, while $H\in\{4,6,8\}$ differ by only $0.21$ points. In contrast,
NewBad1 increases monotonically from $0.052\%$ at $H=1$ to $0.128\%$ at
$H=8$. We therefore select $H=4$ as the earliest point on the EPE plateau,
before evaluating D7 or DRENDS. Longer-lag DTCE also deteriorates beyond
$H=4$, and Sec.~\ref{sec:mapping} shows the same lifetime--risk trade-off
after world-frame accumulation.

\minisection{World-Frame Accumulation.}
\label{sec:mapping}

Using the corrected SCARED-C poses, we accumulate predicted geometry in a
common world frame. For pixels observed in at least three views, world-frame
disagreement is the median standard deviation of $Z$ in excess of the
corresponding ground-truth value. We report the relative reduction in this
excess. At $H=4$, \steer\ improves all $20$ held-out D7
estimator--sequence cells by $7.2$--$17.8\%$ ($12.0\%$ on average), while the
same measurement worsens on development D2.

\begin{table}
\centering
\footnotesize
\caption{
World-frame excess reduction (\%) for RAFT-Stereo~\cite{lipson2021raftstereo}; positive is better.
$H=4$ was selected before this mapping evaluation.
}
\label{tab:map}
\setlength{\tabcolsep}{2.5pt}
\begin{tabular}{@{}lrrrrrr@{}}
\toprule
& \multicolumn{2}{c}{Controls} & \multicolumn{4}{c@{}}{State lifetime} \\
\cmidrule(lr){2-3} \cmidrule(l){4-7}
& Copy-prev. & Ungated & $H{=}1$ & $H{=}2$ & $H{=}4$ & $H{=}6$ \\
\midrule
D2 development & $-54.0$ & $-37.6$ & $-3.6$ & $-8.6$ & $-15.5$ & $-20.2$ \\
D7 held out    & $+2.8$  & $+7.2$  & $+8.9$ & $+10.4$ & $+11.7$ & $+12.2$ \\
\bottomrule
\end{tabular}
\end{table}

For RAFT-Stereo, Table~\ref{tab:map} shows that longer state lifetime increases
both the held-out benefit and the development cost.
 Ungated alignment retains most of the D7 gain but causes
substantially greater damage on D2, indicating that the gate primarily limits
harmful propagation. Copy-previous performs worst overall, confirming that
replaying a stable prediction does not produce consistent world geometry.
The split-level reversal coincides with non-overlapping raw-excess ranges
($0.171$--$0.290$\,mm on D2 versus $0.518$--$1.113$\,mm on D7), but raw
excess does not predict the effect within either split. Mapping
therefore exposes a deployment trade-off rather than a different optimum;
$H=4$ remains selected by the frame-level risk--gain criterion.

\minisection{Comparison with Published Stabilizers.}
\label{sec:bida}

We compare with BiDAStabilizer~\cite{jing2024bida} on its released RAFT-Stereo \emph{robust} checkpoint, which differs from the RAFT-Stereo model of Table~\ref{tab:grid}; both refiners consume the same raw predictions. Frame-wise metrics use all five curated
DRENDS recordings, whereas DTCE excludes Vid11, which is ineligible for
temporal pairing, and requires original frame identifiers to differ by
exactly $k$.

Both refiners improve over the raw estimator. \steer\ achieves lower
frame-wise geometric error, whereas BiDAStabilizer achieves lower DTCE at
every evaluated separation (Table~\ref{tab:heads}); \steer\ nevertheless
improves DTCE over raw for every $k\in\{1,2,4,8\}$. Their Bad1 churn is
similar, but \steer\ recovers $3.09\%$ of pixels while making $1.56\%$ newly
bad, compared with $2.33\%$ and $2.22\%$ for BiDAStabilizer. The corresponding
recovered-to-new-bad ratios are $1.98$ and $1.05$.

This is not a controlled retraining comparison: BiDAStabilizer is
bidirectional, while \steer\ is causal, $62\times$ smaller in trained
parameters, and trained in surgical endoscopy. Moreover, TETHER worsens EPE and Bad1 on Vid13, and Bad1 marginally on Vid14, so its aggregate advantage is not uniform across recordings.

TC-Stereo \cite{zeng2024tcstereo} does not provide a matched
comparison. On SCARED-C, its frame-wise output already underperforms
the common RAFT-Stereo raw estimate ($0.524$ versus $0.303$ EPE), and
its temporal path further increases EPE to $0.622$, with $10.37\%$
Bad1.

\minisection{Design Ablations.}
\label{sec:ablations}

\begin{table}
\centering
\scriptsize
\caption{
Pre-specified design ablations on held-out D7, reported as mean${}\pm{}$sample
standard deviation over three seeds. Evidence denotes input channels and Params
trainable parameters in thousands. Indented rows modify the nearest base; bold
marks the best result per column.
}

\label{tab:ablations}
\setlength{\tabcolsep}{2.2pt}
\begin{tabular}{@{}lccrr@{}}
\toprule
Configuration
& Evidence
& Params (k)
& EPE red.~$\uparrow$
& Bad1 red.~$\uparrow$ \\
\midrule

ResNet-18 evidence~\cite{he2016resnet}
& $142$
& $177.3$
& $5.06\pm0.44$
& $5.15\pm0.34$ \\

\quad no raw app. features
& $78$
& $163.5$
& $5.10\pm0.80$
& $4.89\pm0.31$ \\

\quad full-res. context
& $142$
& $177.3$
& $5.24\pm0.52$
& $5.68\pm0.16$ \\

\quad no convex constraint
& $142$
& $177.4$
& $1.70\pm1.43$
& $\mathbf{6.97\pm0.83}$ \\

\midrule
\highlight
\textbf{\steer\ (ours)}
& $38$
& $154.9$
& $\mathbf{5.61\pm0.42}$
& $5.84\pm0.22$ \\

\quad no disparity correlations
& $13$
& $149.5$
& $4.61\pm0.21$
& $5.36\pm0.68$ \\

\bottomrule
\end{tabular}
\end{table}

Table~\ref{tab:ablations} reports pre-specified design ablations on D7. Removing all 104 ResNet-derived channels yields the 38-channel TETHER configuration, improving EPE and Bad1 reductions by $0.55$ and $0.69$ points
while eliminating three frozen forward passes ($13.8\%$ of runtime). Removing
only the $64$ raw appearance features neither consistently helps nor avoids
the extractor cost; removing \steer's $25$ disparity correlations costs
$1.00$ EPE point.

Full-resolution context preserves parameter count but has a fourfold smaller
receptive field and $16\times$ greater spatial cost, for gains of only $0.18$
EPE and $0.53$ Bad1 points. Removing convexity gives the best Bad1 result but
cuts EPE improvement from $5.06\%$ to $1.70\%$ and raises its seed standard
deviation from $0.44$ to $1.43$ points. Finally, one-seed estimator-specific
specialists lose EPE on four of five estimators and reduce aggregate EPE
improvement by $0.74$ points; their negligible aggregate Bad1 change masks
per-estimator changes up to $0.71$ points. These results support the shared,
convex $38$-channel design.

\minisection{Hard Output Support Is Critical.}
\label{sec:support}
\label{sec:masking}

Enforcing Eq.~\eqref{eq:support} in Eq.~\eqref{eq:fusion} is critical. Without this
confinement, zero-padded or attenuated out-of-bounds memory enters the blend
and propagates until the next re-anchor. On DRENDS, removing the support
increases depth RMSE in all $25$ recording--estimator cells by $221.9\%$ on
average; with support, \steer\ reduces it in all $25$ by $3.5\%$. These
failures can be extremely sparse --- $300$ of $38.8$M pixels in one recording
--- yet dominate RMSE under the invalid-prediction penalty. On SCARED-C the
effect is negligible, showing why this failure is exposed primarily under
domain shift.

\section{Analysis}
\label{sec:analysis}

Aligned memory contains useful geometry but cannot be used indiscriminately:
the raw-versus-memory oracle reduces EPE by $12.74\%$, whereas ungated
propagation worsens it by $3.56\%$ (Table~\ref{tab:closure}). \steer\ recovers
$29.0\%$ of this oracle gain, leaving substantial headroom in deciding where
memory should influence the output.

\minisection{Gate Roles and Intervention Selectivity.}

\begin{figure}[!t]
\centering
\includegraphics[width=\columnwidth]{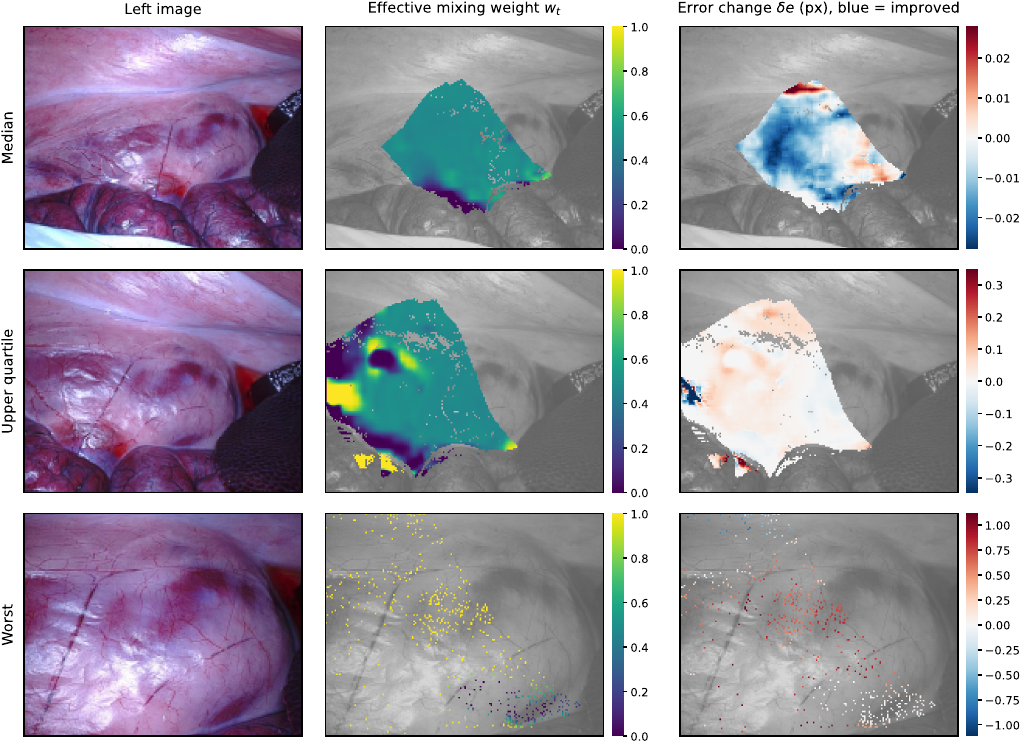}
\caption{
\steer\ interventions on median, upper-quartile, and worst D2 frames, where
$82.8\%$, $26.5\%$, and $12.9\%$ of scored pixels improve, respectively.
The weight $w_t$ controls reliance on aligned memory; $\delta e$ denotes the
change in absolute disparity error, with blue indicating improvement. Dimmed regions lack ground-truth reference and are unscored; $\delta e$ scales are independent
across rows.
}

\label{fig:intervention}
\end{figure}

Setting $r_t=1$ retains only the fusion gate and preserves most of \steer's
EPE reduction ($3.49\%$ versus $3.69\%$), whereas setting $f_t=1$ retains
only the reset gate and yields $2.23\%$. Recovered1 changes little
($0.277$--$0.319\%$), but NewBad1 increases from $0.063\%$ to $0.084\%$
and $0.211\%$: fusion provides most of the gain, while reset suppresses
harmful interventions. Figure~\ref{fig:intervention} also shows that $w_t$
measures reliance on aligned memory rather than confidence. The worst frame
has the highest mean weight ($0.79$), yet only $12.9\%$ of its scored pixels
improve. Consistently, $w_t$ achieves only $0.59$--$0.61$ AUROC on D2 and
$0.49$--$0.51$ on held-out D7 for distinguishing helpful from harmful
interventions, and should not be interpreted as calibrated uncertainty.

\section{Discussion and Limitations}
\label{sec:limits}

\minisection{Evaluation Limits.}

Evaluation on one external domain does not establish universal robustness, and
DRENDS provides a temporally filtered ToF reference rather than independent
stereo ground truth. No-reference temporal consistency is also gameable: on
D4D \cite{docea2026d4d}, copy-previous improves the score by $97.3\%$ and
warped-previous attains zero error by construction. The reference-based
world-frame metric of Sec.~\ref{sec:mapping} does not reward these controls.
Moreover, warp support detects out-of-frame sampling but not internal
disocclusion.

Mapping also exposes a genuine failure: at $H=4$, \steer\ increases
world-frame disagreement on development D2 by $15.5\%$, with all $15$
estimator--sequence cells worsening, despite improving all $20$ held-out D7
cells. The reversal coincides with lower raw excess on D2 but is not explained
by within-split raw-error or pose-quality variation.

\minisection{Runtime and Scope.}

The complete refiner adds $28.9$\,ms and $95.2$\,MB peak VRAM on an H100;
$26.2$\,ms are spent in the two SEA-RAFT passes, compared with $0.67$\,ms for
evidence construction and $1.00$\,ms for the decision head. End-to-end
throughput is therefore set mainly by the stereo estimator, ranging from
$11.6$\,FPS with Fast-FoundationStereo to $1.4$\,FPS with Stereo Anywhere; we
make no real-time claim.

Pinning $C_t^{FB}$ to a constant has negligible held-out effect across three
seeds, suggesting that the reverse-flow pass can be omitted at deployment,
reducing estimated overhead to approximately $15.8$\,ms without retraining.
We evaluate geometric predictions and their world-frame accumulation, not
downstream robotic control, clinical safety, or patient benefit.

\begin{table}[t]
\centering
\scriptsize
\caption{
DRENDS~\cite{loza2026drends} comparison on the common RAFT-Stereo~\cite{lipson2021raftstereo} \emph{robust} output.
Frame-wise metrics use five recordings and $117.4$M pixels; DTCE uses four
temporally eligible recordings and $96.3$M--$90.3$M pair-pixels across
$k=1$--$8$. EPE and DTCE are in cache-grid pixels; Bad1, Rec.1
(Recovered1), and New1 (NewBad1) are percentages. Bold marks the better
refiner; arrows indicate direction.
}
\label{tab:heads}
\setlength{\tabcolsep}{1pt}
\begin{tabular}{@{}lcrrrrrrrr@{}}
\toprule
& & \multicolumn{4}{c}{Frame-wise}
& \multicolumn{4}{c@{}}{DTCE$_{\mathrm c}$~$\downarrow$} \\
\cmidrule(lr){3-6}
\cmidrule(l){7-10}
Method
& Causal
& EPE$_{\mathrm c}$~$\downarrow$
& Bad1$_{\mathrm c}$~$\downarrow$
& Rec.1~$\uparrow$
& New1~$\downarrow$
& $k{=}1$
& $k{=}2$
& $k{=}4$
& $k{=}8$ \\
\midrule
Raw
& ---
& $1.199$
& $44.92$
& ---
& ---
& $.242$
& $.278$
& $.340$
& $.423$ \\

BiDAStab.
& no
& $1.175$
& $44.81$
& $2.33$
& $2.22$
& $\mathbf{.088}$
& $\mathbf{.139}$
& $\mathbf{.220}$
& $\mathbf{.327}$ \\

\highlight
\steer
& yes
& $\mathbf{1.131}$
& $\mathbf{43.39}$
& $\mathbf{3.09}$
& $\mathbf{1.56}$
& $.141$
& $.215$
& $.298$
& $.386$ \\
\bottomrule
\end{tabular}
\end{table}

\section{Conclusion}

We presented \steer, a causal output-space refiner trained once and attached
unchanged to heterogeneous frozen stereo estimators. Trained on three estimators, \steer\ improves mean EPE in all $15$
estimator--evaluation-regime combinations, including two estimators never used
for training, validation, or model selection. On out-of-domain DRENDS,
disparity EPE, cache-grid Bad3, metric-depth MAE, and metric-depth RMSE improve
in all $25$ recording--estimator cells without adaptation.

Matched controls show that these gains do not arise from temporal averaging:
in the D2 control study, the best constant-weight blend recovers substantially less error while introducing $3.4\times$ more new bad pixels, and neither confidence- nor residual-based rules approach \steer. Instead, transfer depends on selectively combining motion-aligned
memory with the current prediction, bounding its recurrence, and enforcing
valid support at the output. The remaining oracle gap and the reversal of
world-frame performance between development and held-out data show that
deciding when temporal memory is reliable remains open. Training and inference code is available at \url{https://github.com/Pampaj7/TETHER}.

\section*{Acknowledgment}
OpenAI ChatGPT was used for language drafting and editing throughout the
manuscript, review of the research code, and generation of the flame and
snowflake icons in Fig.~\ref{fig:system} and Fig.~\ref{fig:architecture}. All technical content and code were
reviewed and verified by the authors.

\balance
\bibliographystyle{IEEEtran}
\bibliography{references}

\begin{thebibliography}{10}
\providecommand{\url}[1]{#1}
\csname url@samestyle\endcsname
\providecommand{\newblock}{\relax}
\providecommand{\bibinfo}[2]{#2}
\providecommand{\BIBentrySTDinterwordspacing}{\spaceskip=0pt\relax}
\providecommand{\BIBentryALTinterwordstretchfactor}{4}
\providecommand{\BIBentryALTinterwordspacing}{\spaceskip=\fontdimen2\font plus
\BIBentryALTinterwordstretchfactor\fontdimen3\font minus
  \fontdimen4\font\relax}
\providecommand{\BIBforeignlanguage}[2]{{%
\expandafter\ifx\csname l@#1\endcsname\relax
\typeout{** WARNING: IEEEtran.bst: No hyphenation pattern has been}%
\typeout{** loaded for the language `#1'. Using the pattern for}%
\typeout{** the default language instead.}%
\else
\language=\csname l@#1\endcsname
\fi
#2}}
\providecommand{\BIBdecl}{\relax}
\BIBdecl

\bibitem{allan2021scared}
M.~Allan \emph{et~al.}, ``{Stereo correspondence and reconstruction of
  endoscopic data challenge},'' arXiv preprint arXiv:2101.01133, 2021.

\bibitem{edwards2022servct}
P.~J.~E. Edwards, D.~Psychogyios, S.~Speidel, L.~Maier-Hein, and D.~Stoyanov,
  ``{SERV-CT: A disparity dataset from cone-beam CT for validation of
  endoscopic 3D reconstruction},'' \emph{Med. Image Anal.}, vol.~76, 2022, art.
  no. 102302.

\bibitem{lipson2021raftstereo}
L.~Lipson, Z.~Teed, and J.~Deng, ``{RAFT-Stereo: Multilevel recurrent field
  transforms for stereo matching},'' in \emph{Proc. Int. Conf. 3D Vis. (3DV)},
  2021, pp. 218--227.

\bibitem{li2022crestereo}
J.~Li \emph{et~al.}, ``{Practical stereo matching via cascaded recurrent
  network with adaptive correlation},'' in \emph{Proc. IEEE/CVF Conf. Comput.
  Vis. Pattern Recognit. (CVPR)}, 2022, pp. 16\,263--16\,272.

\bibitem{bartolomei2025stereoanywhere}
L.~Bartolomei, F.~Tosi, M.~Poggi, and S.~Mattoccia, ``{Stereo Anywhere: Robust
  zero-shot deep stereo matching even where either stereo or mono fail},'' in
  \emph{Proc. IEEE/CVF Conf. Comput. Vis. Pattern Recognit. (CVPR)}, 2025, pp.
  1013--1027.

\bibitem{min2025s2m2}
J.~Min, Y.~Jeon, J.~Kim, and M.~Choi, ``{S$^2$M$^2$: Scalable stereo matching
  model for reliable depth estimation},'' in \emph{Proc. IEEE/CVF Int. Conf.
  Comput. Vis. (ICCV)}, 2025, pp. 26\,729--26\,739.

\bibitem{wen2026fastfoundationstereo}
B.~Wen, S.~Dewan, and S.~Birchfield, ``{Fast-FoundationStereo: Real-time
  zero-shot stereo matching},'' in \emph{Proc. IEEE/CVF Conf. Comput. Vis.
  Pattern Recognit. (CVPR)}, 2026, pp. 7513--7524.

\bibitem{karaev2023dynamicstereo}
N.~Karaev, I.~Rocco, B.~Graham, N.~Neverova, A.~Vedaldi, and C.~Rupprecht,
  ``{DynamicStereo: Consistent dynamic depth from stereo videos},'' in
  \emph{Proc. IEEE/CVF Conf. Comput. Vis. Pattern Recognit. (CVPR)}, 2023, pp.
  13\,229--13\,239.

\bibitem{li2023codd}
Z.~Li \emph{et~al.}, ``{Temporally consistent online depth estimation in
  dynamic scenes},'' in \emph{Proc. IEEE/CVF Winter Conf. Appl. Comput. Vis.
  (WACV)}, 2023, pp. 3017--3026.

\bibitem{jing2024bida}
J.~Jing, Y.~Mao, A.~Qiu, and K.~Mikolajczyk, ``{Match stereo videos via
  bidirectional alignment},'' \emph{IEEE Trans. Pattern Anal. Mach. Intell.},
  vol.~48, no.~8, pp. 9337--9353, 2026.

\bibitem{wang2025ppm}
Y.~Wang \emph{et~al.}, ``{PPMStereo: Pick-and-play memory construction for
  consistent dynamic stereo matching},'' in \emph{Adv. Neural Inf. Process.
  Syst.}, vol.~38, 2025, pp. 107\,170--107\,191.

\bibitem{zeng2024tcstereo}
J.~Zeng, C.~Yao, Y.~Wu, and Y.~Jia, ``{Temporally consistent stereo
  matching},'' in \emph{Computer Vision--ECCV 2024}, ser. Lecture Notes in
  Computer Science, vol. 15089.\hskip 1em plus 0.5em minus 0.4em\relax Cham,
  Switzerland: Springer, 2025, pp. 341--359.

\bibitem{loza2026drends}
G.~Loza-Galindo \emph{et~al.}, ``{A dataset for depth in robotic endoscopy with
  dynamic scenarios (DRENDS)},'' \emph{Sci. Data}, vol.~13, 2026, art. no.
  1163.

\bibitem{tosi2025survey}
F.~Tosi, L.~Bartolomei, and M.~Poggi, ``{A survey on deep stereo matching in
  the twenties},'' \emph{Int. J. Comput. Vis.}, vol. 133, no.~7, pp.
  4245--4276, 2025.

\bibitem{jing2025stereoanyvideo}
J.~Jing, W.~Luo, Y.~Mao, and K.~Mikolajczyk, ``{Stereo Any Video: Temporally
  consistent stereo matching},'' in \emph{Proc. IEEE/CVF Int. Conf. Comput.
  Vis. (ICCV)}, 2025, pp. 20\,836--20\,846.

\bibitem{khan2023pointfusion}
N.~Khan, E.~Penner, D.~Lanman, and L.~Xiao, ``{Temporally consistent online
  depth estimation using point-based fusion},'' in \emph{Proc. IEEE/CVF Conf.
  Comput. Vis. Pattern Recognit. (CVPR)}, 2023, pp. 9119--9129.

\bibitem{luo2020consistent}
X.~Luo, J.-B. Huang, R.~Szeliski, K.~Matzen, and J.~Kopf, ``{Consistent video
  depth estimation},'' \emph{ACM Trans. Graph.}, vol.~39, no.~4, 2020, art. no.
  71.

\bibitem{lai2018blind}
W.-S. Lai, J.-B. Huang, O.~Wang, E.~Shechtman, E.~Yumer, and M.-H. Yang,
  ``{Learning blind video temporal consistency},'' in \emph{Computer
  Vision--ECCV 2018}, ser. Lecture Notes in Computer Science, vol. 11219.\hskip
  1em plus 0.5em minus 0.4em\relax Cham, Switzerland: Springer, 2018, pp.
  179--195.

\bibitem{li2023practical}
P.~Li, Y.~Ding, L.~Li, J.~Guan, and Z.~Li, ``{Towards practical consistent
  video depth estimation},'' in \emph{Proc. ACM Int. Conf. Multimedia Retrieval
  (ICMR)}, 2023, pp. 388--397.

\bibitem{wang2023nvds}
Y.~Wang \emph{et~al.}, ``{NVDS$^{+}$: Towards efficient and versatile neural
  stabilizer for video depth estimation},'' \emph{IEEE Trans. Pattern Anal.
  Mach. Intell.}, vol.~47, no.~1, pp. 583--600, 2025.

\bibitem{yoon2026vdpp}
D.~Yoon, I.~Baek, S.~Han, Y.~Kim, and N.~Kwak, ``{VDPP: Video depth
  post-processing for speed and scalability},'' in \emph{Proc. IEEE/CVF Conf.
  Comput. Vis. Pattern Recognit. Workshops (CVPRW)}, 2026, pp. 3683--3692, eCV
  Workshop.

\bibitem{yasarla2023mamo}
R.~Yasarla, H.~Cai, J.~Jeong, Y.~Shi, R.~Garrepalli, and F.~Porikli, ``{MAMo:
  Leveraging memory and attention for monocular video depth estimation},'' in
  \emph{Proc. IEEE/CVF Int. Conf. Comput. Vis. (ICCV)}, 2023, pp. 8754--8764.

\bibitem{hu2025depthcrafter}
W.~Hu \emph{et~al.}, ``{DepthCrafter: Generating consistent long depth
  sequences for open-world videos},'' in \emph{Proc. IEEE/CVF Conf. Comput.
  Vis. Pattern Recognit. (CVPR)}, 2025, pp. 2005--2015.

\bibitem{chen2025videodepthanything}
S.~Chen \emph{et~al.}, ``{Video Depth Anything: Consistent depth estimation for
  super-long videos},'' in \emph{Proc. IEEE/CVF Conf. Comput. Vis. Pattern
  Recognit. (CVPR)}, 2025, pp. 22\,831--22\,840.

\bibitem{poggi2022continual}
M.~Poggi, A.~Tonioni, F.~Tosi, S.~Mattoccia, and L.~Di~Stefano, ``{Continual
  adaptation for deep stereo},'' \emph{IEEE Trans. Pattern Anal. Mach.
  Intell.}, vol.~44, no.~9, pp. 4713--4729, 2022.

\bibitem{han2026scaredc}
J.~J. Han, A.~Schmidt, M.~Allan, J.~Y. Wu, and O.~Mohareri, ``{SCARED-C:
  Corrected camera poses for endoscopic depth estimation},'' arXiv preprint
  arXiv:2605.16628, 2026.

\bibitem{docea2026d4d}
R.~Docea \emph{et~al.}, ``{The Dresden Dataset for 4D reconstruction of
  non-rigid abdominal surgical scenes},'' arXiv preprint arXiv:2603.02985,
  2026.

\bibitem{long2021edssr}
Y.~Long \emph{et~al.}, ``{E-DSSR: Efficient dynamic surgical scene
  reconstruction with transformer-based stereoscopic depth perception},'' in
  \emph{Medical Image Computing and Computer Assisted Intervention--MICCAI
  2021}, ser. Lecture Notes in Computer Science, vol. 12904.\hskip 1em plus
  0.5em minus 0.4em\relax Cham, Switzerland: Springer, 2021, pp. 415--425.

\bibitem{recasens2021endodepth}
D.~Recasens, J.~Lamarca, J.~M. F{\'a}cil, J.~M.~M. Montiel, and J.~Civera,
  ``{Endo-Depth-and-Motion: Reconstruction and tracking in endoscopic videos
  using depth networks and photometric constraints},'' \emph{IEEE Robot. Autom.
  Lett.}, vol.~6, no.~4, pp. 7225--7232, 2021.

\bibitem{wang2024searaft}
Y.~Wang, L.~Lipson, and J.~Deng, ``{SEA-RAFT: Simple, efficient, accurate RAFT
  for optical flow},'' in \emph{Computer Vision--ECCV 2024}, ser. Lecture Notes
  in Computer Science, vol. 15065.\hskip 1em plus 0.5em minus 0.4em\relax Cham,
  Switzerland: Springer, 2025, pp. 36--54.

\bibitem{teed2020raft}
Z.~Teed and J.~Deng, ``{RAFT: Recurrent all-pairs field transforms for optical
  flow},'' in \emph{Computer Vision--ECCV 2020}, ser. Lecture Notes in Computer
  Science, vol. 12347.\hskip 1em plus 0.5em minus 0.4em\relax Cham,
  Switzerland: Springer, 2020, pp. 402--419.

\bibitem{he2016resnet}
K.~He, X.~Zhang, S.~Ren, and J.~Sun, ``{Deep residual learning for image
  recognition},'' in \emph{Proc. IEEE Conf. Comput. Vis. Pattern Recognit.
  (CVPR)}, 2016, pp. 770--778.

\end{thebibliography}

\end{document}